\documentclass[11pt]{article}

\usepackage[preprint]{acl}

\usepackage{times}
\usepackage{latexsym}

\usepackage{hyperref}
\usepackage{url}
\usepackage{kotex}
\usepackage{booktabs}
\usepackage{graphicx}
\usepackage{multirow, multicol}
\usepackage{amssymb, amsfonts, bbm, amsmath}
\usepackage{stmaryrd}
\usepackage{tcolorbox}
\tcbuselibrary{breakable}
\usepackage{balance}
\usepackage{listings}
\usepackage{xcolor}
\usepackage{colortbl}
\usepackage{arydshln}
\usepackage[normalem]{ulem}

\usepackage{algorithm}
\usepackage{algorithmicx}
\usepackage[indLines=true, noEnd=true]{algpseudocodex}
\algnewcommand\algorithmicinnerfunc{\textbf{Inner function:}}
\algnewcommand\InnerFunc{\item[\algorithmicinnerfunc]}

\lstdefinestyle{mystyle}{
    backgroundcolor=\color{gray!10},   
    basicstyle=\ttfamily\footnotesize,
    keywordstyle=\color{blue}\bfseries,
    commentstyle=\color{green!60!black},
    stringstyle=\color{purple},
    breaklines=true,
    breakatwhitespace=true,
    frame=single,                     
    frameround=tttt,
    numbers=none                      
}
\newtheorem{definition}{Definition}

\usepackage[T1]{fontenc}

\usepackage[utf8]{inputenc}

\usepackage{microtype}

\usepackage{inconsolata}

\usepackage{graphicx}

\title{RepeatMem: Scope-Aware Retrieval for Scope-Complete Queries in Long-Horizon Agent Memory}

\author{Seonho An\\
  KAIST\\
  Daejeon, South Korea \\
  \texttt{asho1@kaist.ac.kr} \\\And
  Min-Soo Kim\thanks{Corresponding author.}\\
  KAIST\\
  Daejeon, South Korea \\ 
  \texttt{minsoo.k@kaist.ac.kr} \\}

\begin{document}
\maketitle
\begin{abstract}
Long-horizon LLM agents increasingly rely on external memory, yet \textbf{scope-complete queries} remain challenging because omitting evidence within a query-defined scope can change the valid answer.  
Existing approaches face a coverage--cost trade-off: full-scan retrieval avoids candidate omission but must repeatedly scan the entire interaction history, whereas cascading retrieval reduces cost but risks irreversibly excluding relevant evidence. Iterative retrieval also cannot reliably detect omissions when the retrieved context provides no indication that relevant evidence is missing.
We introduce \textbf{RepeatMem}, an attachable retrieval module that materializes reusable, query-independent key-to-session access paths as sessions arrive. 
At inference time, RepeatMem generates a Boolean selection program based on the given query, derives scope conditions, expands candidates from constituent posting lists, and ranks them using logical distance and key specificity. 
The resulting scope-aware ranking is fused with the native agent-memory retrieval result. 
Experiments on three long-term memory benchmarks with three agent memory systems show that RepeatMem consistently improves retrieval accuracy and evidence coverage, as well as downstream answer quality, while remaining far more efficient than full-scan retrieval.
Our code is available at this link: \href{https://github.com/asmath472/RepeatMem}{{github.com/asmath472/RepeatMem}}.
\end{abstract}

\section{Introduction}
\label{sec:intro}

As LLM-based agents become increasingly sophisticated, they are widely adopted for complex long-horizon tasks, such as business decision-making~\cite{lee-etal-2024-planrag, pmlr-v235-drouin24a, boisvert2024workarena++} or scientific research~\cite{lu2026towards, asai2026synthesizing}.
However, such tasks fundamentally require reasoning over long contexts, which current agents still struggle to handle due to context length limits~\cite{wu2025longmemeval, tavakoli2026beyond}.
To address this, several studies have suggested an external \textit{agent memory layer (AML)} that allows agents to continuously remember and use past information beyond context length limits~
\cite{hu2025memory, xu2025amem, chhikara2025mem0, fang2026lightmem, liu2026simplemem}.

Despite recent advances in agent memory, answering what we call \textbf{scope-complete queries (SCQs)} remains an open challenge.
SCQs are queries that require complete recall of all relevant information within a \textit{query-defined scope}, as commonly encountered in aggregation and knowledge updates.
In long-horizon agent settings, where new observations continuously arrive in \textit{sessions}, the evidence required by a query can be scattered across many sessions.
Resolving them thus demands complete session-level recall.

\begin{figure*}
    \centering
    \includegraphics[width=\linewidth]{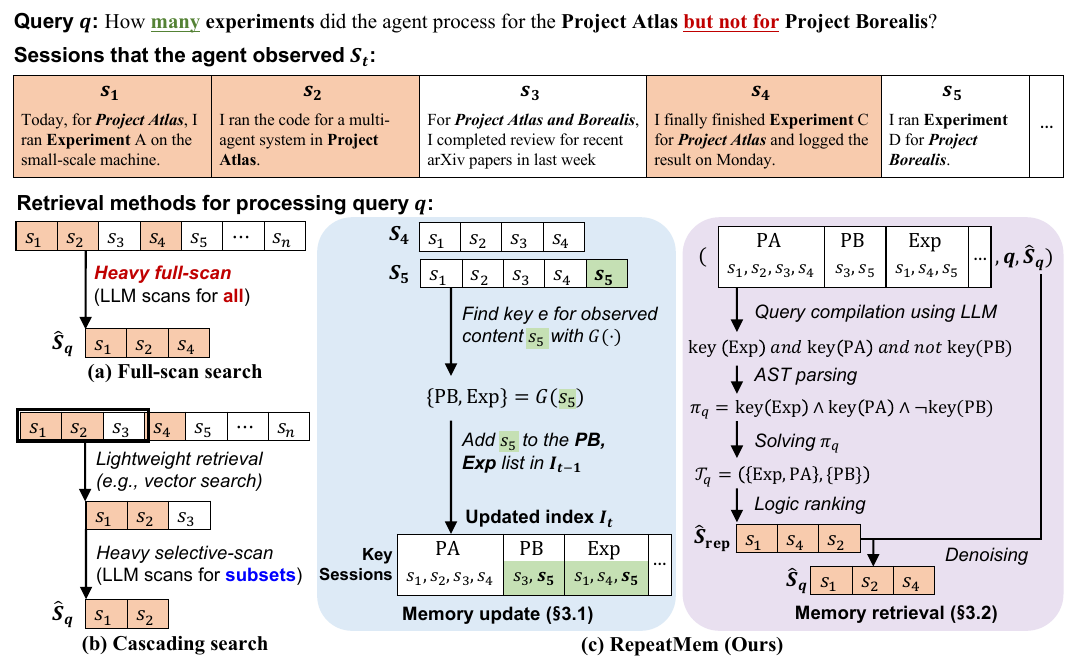}
    \vspace{-0.9cm}
    \caption{
    An SCQ under three memory retrieval approaches. 
    $s_i$ denotes a session. 
    Orange-shaded $s_i$ are relevant to $q$, and unshaded $s_i$ are irrelevant. 
    Exp, PA and PB mean \textit{Experiments}, \textit{Project Atlas} and \textit{Project Borealis}, respectively.
    }
    \vspace{-0.5cm}
    \label{fig:main-figure}
\end{figure*}

However, achieving such completeness creates two fundamental challenges for memory retrieval: (C1) \textit{omitting even a single relevant piece of information can lead to an incorrect answer}, and (C2) \textit{the retrieved content alone cannot logically reveal whether additional relevant information has been omitted.}
Figure~\ref{fig:main-figure} illustrates both challenges: retrieving sessions $s_1$ and $s_2$ while missing $s_4$ yields an incorrect answer (i.e., C1), yet $s_1, s_2$ provide no evidence that session $s_4$ was omitted (i.e., C2).

Existing retrieval methods broadly fall into two categories.
The first is \textit{full-scan search}, where a heavyweight retriever examines every observed session~\cite{chan2025don}.
This avoids candidate omission but incurs prohibitive cost by repeatedly scanning the entire sessions for every query.

The second is \textit{cascading search}~\cite{nogueira2019passage, pradeep2021expando}, where an AML stores or transforms observed sessions into memory, a lightweight retriever selects candidates, and a more expensive retriever processes only this subset.
This substantially reduces cost, but any session omitted from the initial candidate set becomes inaccessible to subsequent stages.
For example, if the lightweight retriever in Figure~\ref{fig:main-figure}~(b) retrieves only $s_1$ through $s_3$, the session $s_4$ can never be recovered by the heavy retrieval. 
Recent work tries to improve recall through iterative or agentic retrieval, where the system conducts additional searches based on the intermediate results~\cite{yao2023react, trivedi-etal-2023-interleaving, ji2026infini}. 
However, iteration does not resolve C2: if omitted evidence leaves no trace in the retrieved documents, the system cannot know that another search is necessary.

This motivates a third design point: \textit{materializing reusable access paths for scope resolution before the query arrives}.
Instead of repeatedly scanning the full interaction history at query time, the system can analyze incoming sessions once and construct reusable access paths over recurring scope anchors, such as entities.
At query time, the query-defined scope can then be resolved over these materialized access paths, providing an explicit scope signal without revisiting all sessions.

Based on this idea, we propose \textbf{RepeatMem}, an attachable module for cost-efficient SCQ retrieval.
RepeatMem maintains a \textit{materialized scope index} $\mathcal{I}_t$ and operates in two stages: (1) \textit{memory update}, which constructs $\mathcal{I}_t$, and (2) \textit{memory retrieval}, which resolves the query-defined scope over $\mathcal{I}_t$.
Here, $\mathcal{I}_t$ maps scope anchors as keys to their corresponding sessions.
During memory update, RepeatMem extracts keys from each observed session $s_i$ and stores key--session relationships in $\mathcal{I}_t$.
For example, in Figure~\ref{fig:main-figure}~(c), RepeatMem extracts the keys $\{\texttt{Exp},\texttt{PB}\}$ from $s_5$ and adds $s_5$ to both entries.

During memory retrieval, an LLM first compiles the natural language query into Python-like code expressing the target scope constraints. RepeatMem then parses this code via an \textit{abstract syntax tree}~(AST) into a Boolean selection program~\cite{schutze2008introduction} and evaluates it over $\mathcal{I}_t$ to rank candidate sessions by how closely they satisfy the program.
For example, in Figure~\ref{fig:main-figure}, because the natural language query requires sessions matching both \texttt{Exp} and {PA} but not \texttt{PB}, the LLM compiles the query into \texttt{key(Exp) and key(PA) and not key(PB)}, and RepeatMem ranks $s_1$, $s_4$, and $s_2$ from the index $\mathcal{I}_t$.
Finally, RepeatMem uses this scope-aware ranking to denoise the existing agent memory method's scope-independent results.

We evaluate the retrieval process of RepeatMem across three agent memory benchmarks, LongMemEval, BEAM and MemBench~\cite{wu2025longmemeval, tavakoli2026beyond, tan-etal-2025-membench} using three state-of-the-art agent memory systems, Mem0, A-Mem and LightMem~\cite{chhikara2025mem0,xu2025amem, fang2026lightmem}.
Across all nine benchmark--baseline combinations, augmenting the native system with RepeatMem consistently improves both Recall@10 and nDCG@10. 
More importantly, the proportion of queries for which \textit{all evidence sessions required to answer the query are retrieved} increases by $2.0$--$62.2$ points in eight of the nine settings.
These results show that RepeatMem can effectively recover missing evidence in challenging settings where explicit information distributed across multiple sessions must be collectively retrieved and reconciled.

\section{Background}
\label{sec:backgrounds}

\subsection{Scope-complete Query}
\label{subsec:scq}

Given observed sessions $S_t = \{s_1, \cdots, s_t\}$ and a query $q$, let $(q,S_t)\vdash a$ denote that $a$ is the \textit{unique valid answer} to $q$ over $S_t$.
Let $S_q \subseteq S_t$ denote the set of oracle sessions for a given $q$.
We define a scope-complete query as follows:

\begin{definition}[Scope-Complete Query]
\label{def:scq}
A query $q$ is a \textbf{scope-complete query} on $S_t$
\textbf{\textit{iff}} there exists a proper subset
$S_{\mathrm{sub}} \subsetneq S_q$ such that
\[
(q,S_q)\vdash a,\quad (q,S_{\mathrm{sub}})\vdash b,\quad a\neq b
\]
\end{definition}

That is, omitting sessions within the query-defined scope can result in a different valid answer.
Typical examples of SCQs include aggregation queries, such as the query in Figure~\ref{fig:main-figure}, and knowledge-update queries~\cite{maharana-etal-2024-evaluating, wu2025longmemeval, tavakoli2026beyond, tan-etal-2025-membench}.
To distinguish retrieved sessions from oracle sessions, let $\hat{S}_q$ denote an AML's \textit{estimate} (i.e., the retrieved session set) of $S_q$ for a given query $q$.
Our goal is to cost-efficiently retrieve $\hat{S}_q$ as close as possible to $S_q$, thereby supporting reliable answers to SCQs.

We exclude the case $S_q=\emptyset$, meaning that the observed sessions contain no evidence sufficient to answer the query ~\cite{maharana-etal-2024-evaluating, wu2025longmemeval}.
Although retrieved results alone cannot establish the absence of relevant sessions, such cases do not satisfy Definition~\ref{def:scq} and therefore fall outside the scope of this work.


\subsection{Agent Memory Layer}
\label{subsec:problem}

\begin{figure}[tb!]
    \centering
    \includegraphics[width=\linewidth]{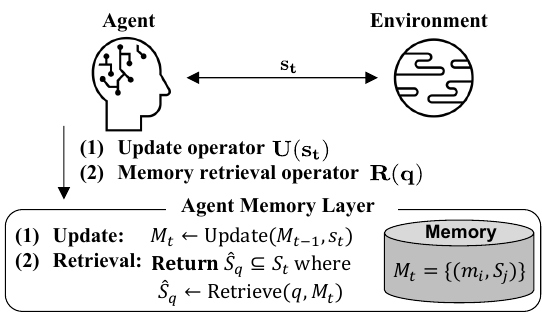}
    \vspace{-0.8cm}
    \caption{Overview of the agent memory layer for SCQs and its update and retrieval operators.}
    \vspace{-0.5cm}
    \label{fig:agent-memory-concept}
\end{figure}

As illustrated in Figure~\ref{fig:agent-memory-concept}, an agent continuously interacts with its environment and observes a sequence of sessions $[s_1, \cdots, s_t]$.
An agent memory layer, or an \textit{AML} for short, supports at least two basic operations: $U$ for \textit{memory update} and $R$ for \textit{memory retrieval}~\cite{hu2025memory, du2026memory}.

Given a newly observed session $s_t$, the update operator $U$ updates the memory state as $M_t=\mathrm{Update}(M_{t-1},s_t)$, where $M_t=\{(m_i,P_i)\}$ denotes the set of memory entries after processing $s_t$. Here, $m_i$ represents the constructed memory content, and $P_i\subseteq S_t$ denotes its source sessions.
Given a query $q$, the retrieval operator $R$ accesses the memory $M_t$ and retrieves a subset of memory entries, $\hat{M}_q \subseteq M_t$.

\paragraph{AML in SCQs}
An AML may construct a memory state $M_t$ from $S_t$ so that evidence distributed across $S_q$ is consolidated into fewer memory entries, potentially reducing evidence omission during retrieval for SCQs.
Thus, appropriately constructing $M_t$ can itself improve agent-memory performance.
However, such a consolidation process may itself lose information from $S_t$, and therefore cannot guarantee preservation of all evidence required by C1.
Accordingly, in this work, AML retrieval is evaluated at the session level. 
When an AML retrieves $\hat{M}_q$, we map it back to the corresponding source sessions for evaluation.
Such source-memory connection is also maintained in many agent memory systems to connect derived memories or semantic artifacts back to their original interactions~\cite{wu2025longmemeval, rasmussen2025zep}.
Thus, the retrieval operator $\mathrm{Retrieve}(\cdot)$ is defined as: $\hat{S}_q=\mathrm{Retrieve}(q,M_t) = \cup_{(m_i,P_i)\in\hat M_q} P_i$

\subsection{Related Work}
\label{subsec:related-works}

Agent memory enables LLM agents to reuse information from past interactions $s_i$ beyond their context windows.
Existing methods construct memory content $m_i$ from each session $s_t$ and mainly differ in how they integrate it into $M_{t-1}$:
(1) Mem0 compares $m_i$ with existing memories $\{m_j\}$ to decide whether to add, update, or delete them~\cite{chhikara2025mem0};
(2) A-Mem links $m_i$ to related memories $\{m_j\}$~\cite{xu2025amem}; and
(3) LightMem uses an LLM to update semantically similar memories $\{m_j\}$~\cite{fang2026lightmem}.

These methods support temporal reasoning and knowledge updates by constructing and revising $M_t$.
However, as discussed in Section~\ref{subsec:problem},  $\hat M_q$ alone cannot reveal whether evidence has been omitted even in such construction, leaving SCQs challenging.


\section{Methods}
\label{sec:methods}

RepeatMem aims to retrieve complete evidence for SCQs without scanning $S_t$ at query time.
To this end, RepeatMem shifts scope resolution \textit{from query time to write time}: it analyzes each session once as it arrives and materializes access paths, over which query-defined scopes are resolved.
RepeatMem attaches to an existing AML without modifying $M_t$, through two operations:
(1) \textit{Memory Update}~(\S\ref{subsec:memory-construction}), which builds a materialized scope index $\mathcal{I}_t$, and (2) \textit{Memory Retrieval}~(\S\ref{subsec:memory-inference}), which resolves the scope of $q$ over $\mathcal{I}_t$ and fuses it with $\hat S_q$.

\subsection{Memory Update}
\label{subsec:memory-construction}

RepeatMem builds $\mathcal{I}_t$ by mapping each key $e$ to its \textit{posting list} $L(e)$,
the sessions containing $e$.
Each posting list serves as an access path: during retrieval, the query-defined scope is expressed as a composition of set operations over posting lists~(\S\ref{subsec:memory-inference}).
Thus, a session is reachable by any query referencing one of its keys, regardless of its similarity rank.

Specifically, given a newly observed session $s_t$ and the previous index $\mathcal{I}_{t-1}$, a key generator $G(s_t)$ extracts short phrases that may serve as retrieval anchors, including named entities, projects, objects, actions, preferences, dates, and technical concepts.
RepeatMem then updates the corresponding session lists with $s_t$ to produce $\mathcal{I}_t$.
Algorithm~\ref{alg:construction} summarizes this process.

\begin{algorithm}[t]
\caption{RepeatMem Memory Update}
\label{alg:construction}
\begin{algorithmic}[1]
\Require Newly observed session $s_t$, index $\mathcal I_{t-1}$
\InnerFunc Key generator $G(\cdot)$
\Ensure Updated index $\mathcal I_t$

\State $\mathcal{I}_t \gets \mathcal{I}_{t-1}$;

\For{$e \in G(s_t)$} \Comment{Extract retrieval keys}
    \If{$e$ occurs in $s_t$}
        \If{$e \notin \mathcal{I}_t$}
            \State $L(e) \gets \emptyset$;
        \EndIf
        \vspace{1mm}
        \State $L(e) \gets L(e) \cup \{s_t\}$;
    \EndIf
\EndFor
\vspace{1mm}
\State \Return
$\mathcal{I}_t=
\left\{
(e,L(e))
\;\middle|\;
L(e)\neq\emptyset
\right\}$;
\end{algorithmic}
\end{algorithm}

RepeatMem processes each session once on arrival, so constructing $\mathcal{I}_t$ grows linearly with the number of sessions.
Because it depends only on $s_t$ and $\mathcal{I}_{t-1}$, it runs in parallel with the AML update.


\subsection{Memory Retrieval}
\label{subsec:memory-inference}

Given a query $q$, the native retrieval result $\hat{S}_q$, and the index $\mathcal{I}_t$, RepeatMem returns a refined session ranking $\hat S_{q}$ through three steps: (1) \textit{query compilation}; (2) \textit{posting inference}; and (3) \textit{denoising}.
We detail this in Algorithm~\ref{alg:inference}.

\subsubsection{Query Compilation}

In this step, RepeatMem represents the scope of $q$ as a \textit{Boolean selection program} $\pi_q$: a Boolean formula over index keys whose value is a set of sessions, computed by set operations over posting lists.
Thus, every indexed session within the scope is reachable, including sessions that a cascading method might miss (e.g., $s_4$ in Figure~\ref{fig:main-figure}~(c)).
$\mathrm{LLMCompile}(q,\mathcal{I}_t)$ generates $\pi_q$ by examining all keys in $\mathcal{I}_t$.
The abstract grammar of $\pi_q$ is defined as follows:
\begin{align}
\pi := {} & \mathrm{key}(e) \mid \pi \wedge \pi \mid \pi \vee \pi \mid \neg\pi \mid \emptyset
\label{eq:grammar}
\end{align}
The operators $\wedge$, $\vee$, and $\neg$ represent conjunction, disjunction, and negation, respectively.
For example, $\pi_q=\mathrm{key}(\texttt{PA})\vee\mathrm{key}(\texttt{PB})$ selects sessions that contain at least one of the keys \texttt{PA} and \texttt{PB}.

\paragraph{Query Compilation and AST Parsing}
To facilitate code generation by the LLM and ensure conformance to the grammar in Eq.~\ref{eq:grammar}, $\mathrm{LLMCompile}(q,\mathcal{I}_t)$ first generates a Python-like expression using a restricted surface syntax.
As $\mathrm{LLMCompile}$ takes only the indexed keys,
resolving the scope does not require revisiting $S_t$ at query time.
RepeatMem then parses the expression into an AST and maps only predefined AST patterns to the corresponding constructs in Equation~\ref{eq:grammar}.
Expressions outside this restricted language are rejected, and the LLM is prompted once to repair invalid expressions.
We provide the complete parsing and validation rules in Appendix~\ref{appendix:ast}.

For example, consider the natural language query in Figure~\ref{fig:main-figure}: 
\textit{How many experiments did the agent process for Project Atlas but not for Project Borealis?}
From the index $\mathcal{I}_t$, $\mathrm{LLMCompile}(q, \mathcal{I}_t)$ identifies the relevant keys \texttt{Exp}, \texttt{PA}, and \texttt{PB}, and formulates the target scope constraints as the following Python-like expression:
\begin{lstlisting}[language=Python, columns=flexible]
key("Exp") and key("PA") and not key("PB")
\end{lstlisting}
The AST parser 
deterministically maps the AST nodes to the formal selection program:
$\pi_q = \mathrm{key}(\texttt{Exp}) \wedge \mathrm{key}(\texttt{PA}) \wedge \neg \mathrm{key}(\texttt{PB})$.

\subsubsection{Posting Inference}
\label{subsubsec:posting-inference}

In this step, RepeatMem uses the Boolean selection program $\pi_q$ to retrieve $\hat S_\text{rep}$, sessions relevant to the query-defined scope.
Specifically, posting inference consists of two stages.
First, \textit{Solving $\pi_q$} identifies the conditions under which $\pi_q$ is satisfied and retrieves candidate sessions through the corresponding posting lists.
Second, \textit{Logic Ranking} ranks these candidates by their \textit{logical distance} to the nearest satisfying condition, retaining partial matches since the evidence required by a query may be distributed across multiple sessions.

\paragraph{Solving $\pi_q$}
The grammar in Eq.~\ref{eq:grammar} defines a finite propositional formula over indexed keys.
Thus, the satisfiability of a compiled program $\pi_q$ is decidable~\cite{10.1145/800157.805047}.
RepeatMem represents such satisfying conditions of $\pi_q$ as a set of \textit{truth cubes} $\mathcal{T}_q$.
Each truth cube $\tau_j=(A_j,F_j)$ consists of a set of required keys $A_j$ and a set of forbidden keys $F_j$.
For example, the query in Figure~\ref{fig:main-figure} yields the truth cube
$(\{\texttt{Exp,PA}\}, \{\texttt{PB}\})$,
indicating that \textit{Experiment} and \textit{Project Atlas} must be present while \textit{Project Borealis} must be absent.

\paragraph{Logic Ranking}

Let $E_q$ denote the keys in $\pi_q$, and
$K_q(s)=\{e\in E_q\mid s\in L(e)\}$ the keys observed in session $s$.
Given $\mathcal{T}_q$, we define the logical distance as minimum Hamming distance~\cite{2887965.2888049} from $s$ to any satisfying assignment
of $\pi_q$:
\begin{align*}
d(s,q)\!=\!\min_{(A_j,F_j)\in\mathcal{T}_q}\!\!
\left(
|A_j\setminus K_q(s)|
\!+\!
|F_j\cap K_q(s)|
\right)
\end{align*}

The distance $d(s,q)$ measures the minimum number of required or forbidden key conditions violated by a session.
Ties are resolved by the IDF sum of matched required keys:
\begin{align*}
h(s,q)
=
\sum_{e\in E_q^+\cap K_q(s)}
\left(
\log\frac{|S_t|+1}{|L(e)|+1}+1
\right)
\end{align*}
where $E_q^+=\bigcup_{(A_j,F_j)\in\mathcal{T}_q}A_j$.
The score $h(s,q)$ calculates the IDF score over required keys.
For example, in Figure~\ref{fig:main-figure}~(c), $s_1$ and $s_4$ are ranked first because they satisfy the truth cube and thus have $d(s_i,q)=0$, followed by $s_2$, which lacks the key \texttt{Exp} and therefore has $d(s_2,q)=1$.

\begin{algorithm}[t]
\caption{RepeatMem Memory Retrieval}
\label{alg:inference}
\begin{algorithmic}[1]
\Require Query $q$, retrieved sessions $\hat S_q$, index $\mathcal I_t$.
\Ensure Retrieved sessions $\hat S_{q}$
\State $\pi_q \gets \Call{LLMCompile}{q,\mathcal I_t}$; \Comment{Query comp.}
\State $\mathcal T_q \gets \Call{TruthCubes}{\pi_q}$; \Comment{SAT solving}
\State $C \gets \emptyset$; $S \gets \bigcup_{e\in\mathcal{I}_t}L(e)$ \Comment{Indexed sessions}
\For{$(A_j,F_j)\in\mathcal T_q$}
    \If{$A_j\neq\emptyset$}
        \State $C \gets C \cup \bigcup_{e\in A_j}L(e)$;
    \Else
        \State $C \gets C \cup
        \left(S\setminus\bigcup_{e\in F_j}L(e)\right)$;
    \EndIf
\EndFor
\vspace{1mm}
\State $\hat  S_{\mathrm{rep}} \gets [\,]$;
\For{$s\in C$}
    \State compute $d(s,q)$ and $h(s,q)$;
    \State \Call{Append}{$\hat  S_{\mathrm{rep}},s$};
\EndFor
\vspace{1mm}
\State Sort $\hat  S_{\mathrm{rep}}$ by $(d,-h)$; \Comment{Sort by Hamming dist., tie-break by IDF}
\State $\hat S_q \gets \mathrm{Denoise}(\hat S_q, \hat S_{\mathrm{rep}})$ \Comment{Denoising}
\State \Return $\hat S_{\mathrm{q}}$;
\end{algorithmic}
\end{algorithm}

\subsubsection{Denoising}
\label{subsubsec:repeatmem-denoising}

The native AML ranking can be noisy with respect to the query-defined scope: semantically similar
sessions may rank highly without contributing to scope coverage.
RepeatMem therefore fuses its scope-aware ranking $\hat S_{\mathrm{rep}}$ with the given native ranking $\hat S_q$ via rank fusion.
Because fusion operates over the union of both rankings, it promotes in-scope sessions and introduces
sessions absent from the native result, reducing scope-level noise while retaining the native relevance signal.
For example, $s_4$, missing from the native result $[s_1, s_2]$ in Figure~\ref{fig:main-figure}~(b--c),
enters the final result through $\hat S_{\mathrm{rep}}$.

\section{Experimental Evaluation}
\label{sec:experiments}


\subsection{Baselines}
\label{subsec:baselines}

We evaluate RepeatMem on three AMLs:
\textbf{LightMem}~\cite{fang2026lightmem}, \textbf{A-Mem}~\cite{xu2025amem}, and \textbf{Mem0}~\cite{chhikara2025mem0} using the MemoryData framework~\cite{zhoumemorydata2026}; and full-scan retrieval method.
For each memory, we compare its native retrieval against the same AML augmented with RepeatMem.
We use each method's native memory construction and retrieval pipeline, and map $\hat M_q$ back to their source sessions $P_i$ before evaluation, as we discussed in Section~\ref{subsec:problem}.
For RepeatMem and full-scan, we only use user messages as observed sessions, and the native AMLs follow their input protocols.
The compiled query program is cached and reused across AMLs to ensure identical RepeatMem retrieval signals.
For downstream generation, we use the top five retrieved sessions.

\paragraph{Models}
RepeatMem uses \texttt{gpt-5-mini} for both key generation $G(s_t) $ and query compilation $\Call{LLMCompile}{q,\mathcal{I}_t}$; full-scan uses \texttt{gpt-5-mini}; AMLs use \texttt{gpt-5-nano} as the LLM with minimal reasoning effort.
Unless otherwise specified, we use \texttt{text-embedding-3-small} as the embedding model.
Prompts for RepeatMem and full-scan are detailed in Appendix~\ref{appendix:prompts-repeatmem}.
We also discuss the impact of different backbone models on RepeatMem in Appendix~\ref{appendix:model-variations}.
For the computation time analysis in Section~\ref{subsec:efficiency}, we use \texttt{Qwen2.5-3B-Instruct} with two NVIDIA A100 80GB GPUs as the LLM, and \texttt{bge-m3} with a single NVIDIA A100 80GB GPU as the embedding model, respectively.
For the downstream generation experiments, we use \texttt{gpt-5-nano} as a generative LLM and the specific prompt detailed in Appendix~\ref{appendix:prompts-eval}.
RepeatMem candidates are fused with native retrieval using RRF~\cite{cormack2009reciprocal}.
We discuss alternative fusion methods in Appendix~\ref{subsec:fusion-algs}.

\subsection{Datasets}
\label{subsec:datasets}

We evaluate RepeatMem on three long-term memory benchmarks, summarized in Table~\ref{tab:datasets}. 
For LongMemEval~\cite{wu2025longmemeval}, we use all 500 questions from the cleaned LongMemEval-S split, treating each original session as a retrieval document; each query has one to six oracle documents. 
For BEAM~\cite{tavakoli2026beyond}, we use the 100K-scale benchmark containing 20 conversations and 400 questions, where each adjacent user--assistant turn pair forms a retrieval document; 45 queries without predefined oracle sessions are excluded from retrieval evaluation. 
For further evaluation on SCQs, we use the aggregative slice of the FirstAgent view in MemBench~\cite{tan-etal-2025-membench}, covering the roles and events branches (yielding 1,000 questions).
Each memory step is treated as a retrieval document, and target steps are mapped to their source documents.
For computation time experiments, we conduct open-model experiments on the LongMemEval dataset.

\begin{table}[htb!]
\centering
\resizebox{\columnwidth}{!}{
\vspace{-0.1cm}
\begin{tabular}{lrrr}
\toprule
Statistics & LongMemEval & BEAM & MemBench \\
\midrule
\# of Corpora $\mathcal{S}$     & 500    & 20    & 1,000   \\
\# of Queries     & 500    & 355   & 1,000   \\
Avg. \# of oracle $s_t$  & 1.9    & 2.4   & 9.0   \\
\# of total $s_t$ & 23,854 & 2,866 & 136,596 \\
\bottomrule
\end{tabular}
}
\vspace{-0.3cm}
\caption{Statistics of the retrieval evaluation datasets.}
\vspace{-0.4cm}
\label{tab:datasets}
\end{table}

\subsection{Evaluation Metrics}
\label{subsec:metrics}

We evaluate retrieval using Recall@10 and nDCG@10.
We additionally report \textit{full coverage}, which measures whether all oracle documents are retrieved:
$\mathrm{FC@k}(q)=\mathbbm{1}[S_q\subseteq \mathrm{Topk}(\hat S_q)]$.

To avoid giving RepeatMem additional output slots when a native retriever returns fewer than ten sessions, the final budget for query $q$ is determined as $B_q\!=\!\min(10,\!|\hat S_q^{\mathrm{native}}|)$.
To distinguish each method's output, we denote $\hat{S}_q^{X}$ as the sessions retrieved for $q$ by method $X$.

For the generation experiment, we employ LLM-as-a-Judge using OpenAI's \texttt{gpt-5-mini} model. The detailed evaluation prompt is in Appendix~\ref{appendix:prompts-eval}. 
To eliminate positional bias, we run the baseline and the RepeatMem-attached baseline twice by swapping their positions, and report the results.

\section{Results and Discussions}
\label{sec:results}

\subsection{Scope-Complete Retrieval Effectiveness}
\label{subsec:retrieval-results}

Table~\ref{tab:repeatmem_retrieval} reports retrieval performance when RepeatMem is attached to three agent memory systems across three benchmarks.
We additionally report full-scan retrieval as a reference that removes candidate omission by examining the entire sessions.

\begin{table*}[t]
\centering
\renewcommand{\arraystretch}{0.9}
\resizebox{\textwidth}{!}
{
\begin{tabular}{l ccc ccc ccc}
\toprule
\multirow{2}{*}{\textbf{Method}} 
& \multicolumn{3}{c}{\textbf{LongMemEval}}
& \multicolumn{3}{c}{\textbf{BEAM}}
& \multicolumn{3}{c}{\textbf{MemBench}} \\
\cmidrule(lr){2-4}
\cmidrule(lr){5-7}
\cmidrule(lr){8-10}

& R@10 & nDCG@10 & FC@10
& R@10 & nDCG@10 & FC@10
& R@10 & nDCG@10 & FC@10 \\
\midrule

\textbf{Full-scan} \\

Full-Scan
& 96.3 & 91.8 & 93.0
& 61.9 & 45.7 & 50.1
& 51.0 & 57.5 & 6.7 \\

\midrule
\textbf{Cascading} \\

Mem0~\cite{chhikara2025mem0}
& 31.6 & 27.4 & 17.8
& 15.4 & 13.8 & 6.8
& 8.3 & 11.0 & 0.0 \\
\quad + RepeatMem \textbf{(ours)}
& \textbf{90.3} & \textbf{71.6} & \textbf{80.0}
& \textbf{45.6} & \textbf{32.3} & \textbf{28.7}
& \textbf{31.6} & \textbf{34.1} & 0.0 \\

A-Mem~\cite{xu2025amem}
& 87.7 & 78.2 & 80.2
& 55.4 & 45.1 & 40.6
& 45.2 & 48.8 & 5.4 \\
\quad + RepeatMem \textbf{(ours)}
& \textbf{95.8} & \textbf{92.8} & \textbf{91.6}
& \textbf{60.6} & \textbf{49.9} & \textbf{47.9}
& \textbf{56.1} & \textbf{60.5} & \textbf{12.4} \\

LightMem~\cite{fang2026lightmem}
& 96.4 & 91.0 & 93.4
& 62.7 & 50.9 & 50.1
& 62.0 & 65.0 & 21.7 \\
\quad + RepeatMem \textbf{(ours)}
& \textbf{98.4} & \textbf{95.6} & \textbf{96.8}
& \textbf{63.7} & \textbf{51.5} & \textbf{52.1}
& \textbf{66.9} & \textbf{70.9} & \textbf{27.1} \\
\bottomrule
\end{tabular}
}
\vspace{-0.3cm}
\caption{Retrieval performance (\%) on three agent memory datasets. Bold indicates improvements over the corresponding baseline. R@k denotes \textit{Recall@k}.}
\vspace{-0.3cm}
\label{tab:repeatmem_retrieval}
\end{table*}

We first evaluate FC@10, which measures whether all evidence required by a scope-complete query is retrieved.
RepeatMem improves FC@10 in \textbf{eight of the nine benchmark--baseline combinations}.
Specifically, it improves FC@10 across LongMemEval, BEAM, and MemBench by an average of $13.4$ percentage points.
These results show that RepeatMem more frequently recovers the complete evidence set required by SCQs across different native AMLs.
Notably, in terms of nDCG@10, RepeatMem-augmented A-Mem and LightMem outperform full-scan on all three benchmarks, showing that exhaustive access alone does not ensure accurate ranking.

RepeatMem also improves conventional retrieval metrics.
Recall@10 and nDCG@10 increase in \textbf{all nine} benchmark--baseline combinations, with average gains of $16.0$ and $14.2$ percentage points, respectively.
These results show that improving scope completeness does not trade off conventional ranking quality; the scope-aware signal consistently complements native AMLs.

\subsection{Cost Analysis}
\label{subsec:efficiency}

To evaluate the computational efficiency of our approach, we conduct two cost analyses: (1) computation time and (2) storage overhead.

\paragraph{Computation Time}
Table~\ref{tab:efficiency} reports the construction and inference time of RepeatMem and the four baselines.
Cascading methods are fastest at $0.02$--$0.12$ seconds per query, but they operate over a restricted candidate set: once an in-scope memory is omitted, later stages cannot recover it, leaving many SCQs with incomplete evidence (Table~\ref{tab:repeatmem_retrieval}).
Full-scan removes this bottleneck by scanning all of $S_t$, but incurs a prohibitive time of $13.1$ seconds per query.

\begin{table}[t]
\centering
\resizebox{\columnwidth}{!}
{
\begin{tabular}{lrr}
\toprule
\textbf{Method}
& \textbf{Construction Time}
& \textbf{Inference Time} \\
\midrule
Full-Scan & 0.0 sec & 13.1 sec \\
\midrule
Mem0 & 309.7 sec & 0.12 sec \\
A-Mem & 155.7 sec & 0.02 sec \\
LightMem & 4.4 sec & 0.07 sec \\
\midrule
RepeatMem \textbf{(ours)} & 8.0 sec & 1.2 sec \\
\bottomrule
\end{tabular}
}
\vspace{-0.3cm}
\caption{
Efficiency comparison. Construction time is per corpus; inference time is per query. 
For measuring inference time, we exclude failed runs.
}
\vspace{-0.2cm}
\label{tab:efficiency}
\end{table}

RepeatMem reduces this cost to $1.2$ seconds per query, providing a \textbf{10.9$\times$} speedup over full-scan.
It achieves this by paying a one-time construction cost of $8.0$ seconds per corpus to materialize reusable scope-access paths, instead of repeatedly performing semantic full scans for each query.

Notably, A-Mem and Mem0 incur heavy write-time costs ($155.7$ and $309.7$ seconds per corpus, 19.5 and 38.7$\times$ higher than RepeatMem) by agentically reorganizing $M_t$ during construction.
Yet, despite this overhead, their native retrieval still fails to reliably recover complete SCQ evidence (Table~\ref{tab:repeatmem_retrieval}).
This empirically supports the two design directions in Section~\ref{subsec:problem}: sophisticated construction of $M_t$ alone cannot resolve SCQs, whereas directly resolving $S_q$ at retrieval time achieves higher coverage at lower cost.

\paragraph{Storage}
Next, we evaluate the storage overhead across memory approaches.
Table~\ref{tab:memory_storage_mb} shows the average per-corpus storage, measuring $\mathcal{I}_t$ for RepeatMem and $M_t$ for the baselines.
RepeatMem maintains a remarkably compact storage ($0.26$--$0.46$\,MB per corpus), achieving the lowest average storage across three benchmarks.
This shows that materializing key-to-session access paths yields substantial completeness gains without incurring prohibitive index storage overhead.

\begin{table}[t]
\centering
\resizebox{\columnwidth}{!}
{
\begin{tabular}{lrrrr}
\toprule
\textbf{Method} & \textbf{LongMemEval} & \textbf{BEAM} & \textbf{MemBench} & \textbf{Avg.} \\
\midrule
Mem0 & 3.01 & 2.16 & 1.23 & 2.13 \\
A-Mem & \underline{0.58} & \underline{0.86} & \textbf{0.25} & \underline{0.56} \\
LightMem & 0.85 & 2.84 & 2.26 & 1.98 \\
\midrule
RepeatMem \textbf{(ours)} & \textbf{0.43} & \textbf{0.46} & \underline{0.26} & \textbf{0.38} \\
\bottomrule
\end{tabular}
}
\vspace{-0.3cm}
\caption{Average memory index storage (MB) per corpus across three benchmarks.
\textbf{Bold} and \underline{underline} denote best and second-best results.
}
\vspace{-0.2cm}
\label{tab:memory_storage_mb}
\end{table}

\subsection{Downstream Answering Performance}
\label{subsec:generation-results}

Table~\ref{tab:win_ratio} reports the downstream generation win rate when RepeatMem is attached to existing memory systems.
Across all evaluated settings, RepeatMem consistently outperforms the native baselines, achieving win rate greater than 50\% with an average of 54.8\%.
This demonstrates that our scope-complete retrieval improvements translate into more reliable downstream answering, confirming that accurate scope resolution strengthens overall agent memory capability.


\begin{table}[t]
\centering
\small
{
\begin{tabular}{lccc}
\toprule
\textbf{Methods} & \textbf{LongMemEval} & \textbf{BEAM} & \textbf{MemBench} \\
\midrule
Mem0 & 65.7\% & 56.5\% & 51.2\% \\
A-Mem & 57.0\% & 56.9\% & 50.5\% \\
LightMem & 53.7\% & 51.3\% & 50.4\% \\
\bottomrule
\end{tabular}
}
\vspace{-0.2cm}
\caption{Win rate of RepeatMem attached to baselines across three benchmarks.}
\vspace{-0.3cm}
\label{tab:win_ratio}
\end{table}

\subsection{Analysis of Retrieval Improvements}
\label{subsec:mechanism-analysis}

\paragraph{Effectiveness of the Materialized Scope Index}
To examine the contributions of the materialized scope index and LLM-based key selection separately, we evaluate an additional baseline, \textit{Index-only}.
This baseline uses the same index as RepeatMem but selects the same number of keys using an embedding model and ranks sessions by IDF.
Table~\ref{tab:index_only} shows that Index-only improves native retrieval in eight of the nine settings, although its gains remain smaller than those of RepeatMem.
These results suggest that the materialized scope index improves retrieval on its own, while RepeatMem's query processing provides further gains.

\begin{table}[t]
\centering
\small
\resizebox{\columnwidth}{!}
{
\begin{tabular}{lccc}
\toprule
\textbf{Methods} & \textbf{LongMemEval} & \textbf{BEAM} & \textbf{MemBench} \\
\midrule
Mem0     & \underline{68.3} & \underline{30.7} & \underline{32.9} \\
A-Mem    & \underline{90.0} & \underline{47.5} & \underline{59.1} \\
LightMem & \underline{93.9} & 49.2 & \underline{68.0} \\
\bottomrule
\end{tabular}
}
\vspace{-0.2cm}
\caption{The nDCG@10~(\%) of AMLs with Index-only across three benchmarks.
\underline{Underline} indicates gains over native baseline, but below RepeatMem.
}
\vspace{-0.1cm}
\label{tab:index_only}
\end{table}

\paragraph{Effectiveness of Hamming Distance}
We next examine how the compiled query should be executed to retrieve evidence distributed across sessions.
Strict execution retrieves only sessions satisfying a truth cube, while Hamming-based execution also considers partial matches.
As shown in Table~\ref{tab:execution-ablation}, Hamming increases nDCG@10 from 51.1\% to 58.6\% and FC@10 from 28.1\% to 35.4\%, even without IDF.
Adding IDF further improves nDCG@10 to 61.4\%.
These results suggest that preserving partial matches helps recover evidence distributed across sessions, which strict execution may exclude.

\begin{table}[t]
\centering
\renewcommand{\arraystretch}{1.05}
\resizebox{\columnwidth}{!}{
\begin{tabular}{lrrr}
\toprule
Policies
& Recall@10
& nDCG@10
& FC@10 \\
\midrule
Strict w/o IDF
& 50.0
& 51.1
& 28.1 \\
Strict w/ IDF
& 51.4
& 53.9
& 28.2 \\
Hamming w/o IDF
& 58.2
& 58.6
& 35.4 \\
Hamming w/ IDF (ours)
& \textbf{59.4}
& \textbf{61.4}
& \textbf{35.4} \\
\bottomrule
\end{tabular}
}
\vspace{-0.2cm}
\caption{
Ablation of compiled-query execution. 
We report RepeatMem alone, averaged over queries and then over the three benchmarks.
}
\vspace{-0.5cm}
\label{tab:execution-ablation}
\end{table}

\paragraph{RepeatMem versus Lexical Search}
Having examined these components, we further investigate whether similar improvements can be achieved using conventional lexical retrieval.
We compare RepeatMem with BM25~\cite{robertson2009probabilistic} and fuse BM25 results with native memory retrievers using the same RRF method.
Table~\ref{tab:bm25-experiment} shows that BM25 is competitive with RepeatMem on BEAM, but RepeatMem achieves higher nDCG@10 on LongMemEval and substantially higher performance on MemBench.
Moreover, combining BM25 with RepeatMem further improves performance on BEAM and LongMemEval, suggesting that their retrieval signals are complementary.

\begin{table}[t]
\centering
\renewcommand{\arraystretch}{0.9}
\resizebox{\columnwidth}{!}
{
\begin{tabular}{lccc}
\toprule
\textbf{Methods} & \textbf{LongMemEval} & \textbf{BEAM} & \textbf{MemBench} \\
\midrule
BM25 & 84.3 & 47.1 & 31.2 \\
RepeatMem & 86.2 & 39.5 & 58.5 \\
\midrule
Mem0\underline{+BM25} & 50.1 & 30.4 & 23.3 \\
A-Mem\underline{+BM25} & 86.6 & 49.6 & 48.8 \\
LightMem\underline{+BM25} & 92.1 & 51.1 & 57.2 \\
\midrule
RepeatMem\underline{+BM25} & 94.0 & 49.5 & 55.5 \\
\bottomrule
\end{tabular}
}
\vspace{-0.2cm}
\caption{The average nDCG@10 (\%) values across three benchmarks. \underline{+BM25} denotes RRF fusion with BM25.}
\vspace{-0.3cm}
\label{tab:bm25-experiment}
\end{table}

To examine how effectively each method recovers missing evidence, we measure the new-gold ratio $r$ for each query $q$, defined as follows: 
\[
r(q):=\frac{|(\hat S_\text{q}^\text{RepeatMem}\setminus \hat S_q^\text{native})\cap S_q|}{|(\hat S_\text{q}^\text{RepeatMem}\setminus \hat S_q^\text{native})|}
\]
As shown in Table~\ref{tab:gold-ratio}, RepeatMem achieves a 2.6--29.5$\times$ higher new-gold ratio than BM25 across all nine settings.
Lexical retrieval may introduce sessions sharing surface terms with the query without satisfying its scope.
RepeatMem instead derives candidates from the query-defined composition of indexed keys, recovering previously missed evidence more selectively.
These results indicate that RepeatMem's improvements cannot be explained solely by adding lexical retrieval.

\begin{table}[htb]
\centering
\renewcommand{\arraystretch}{1}
\resizebox{\columnwidth}{!}{
\begin{tabular}{lcccccc}
\toprule
\multirow{2}{*}{\textbf{Methods}} & \multicolumn{2}{c}{\textbf{LongMemEval}} & \multicolumn{2}{c}{\textbf{BEAM}} & \multicolumn{2}{c}{\textbf{MemBench}} \\
\cmidrule(lr){2-3} \cmidrule(lr){4-5} \cmidrule(lr){6-7}
& BM25 & R.M. & BM25 & R.M. & BM25 & R.M. \\
\midrule
Mem0 & 5.6 & \textbf{72.5} & 4.4 & \textbf{11.3} & 25.4 & \textbf{67.0} \\
A-Mem & 0.4 & \textbf{11.8} & 1.4 & \textbf{4.0} & 15.7 & \textbf{58.0} \\
LightMem & 0.1 & \textbf{1.2} & 1.3 & \textbf{3.6} & 10.6 & \textbf{41.8} \\
\bottomrule
\end{tabular}
}
\vspace{-0.3cm}
\caption{The new-gold ratio (\%) of BM25 and RepeatMem~(R.M.) across three benchmarks.}
\vspace{-0.3cm}

\label{tab:gold-ratio}
\end{table}




\section{Conclusion}
\label{sec:conclusion}
We presented RepeatMem, an attachable retrieval module for scope-complete queries in long-horizon agent memory. 
To solve scope-complete queries, RepeatMem maintains predefined materialized access paths over sessions, programs the scope using these paths, and then uses the retrieved scope results to denoise the native session ranking. 
Across three benchmarks and three memory systems, RepeatMem improves Recall@10 and nDCG@10 in all nine evaluated settings, yielding average gains of 16.0 and 14.2 percentage points, respectively. 
RepeatMem also improves FC@10 in eight of nine settings, with gains of up to 62.2 percentage points. 
Moreover, our retrieval improvements are effective for downstream answering, demonstrating win rates of 50.4\% to 65.7\% in LLM-as-a-Judge evaluations.
These results suggest that resolving scope at write time is a practical path toward complete evidence retrieval in long-horizon agent memory.


\section*{Limitations}
\label{sec:limitations}

RepeatMem currently compiles queries into Boolean combinations of indexed keys. 
This representation captures many entity-, attribute-, and exclusion-based scopes, but does not directly express richer predicates such as ordering, numerical comparison, or relational constraints. 
Extending the scope language could be a future work.

\section*{Ethical Considerations}

RepeatMem is designed to improve retrieval from long-term agent contexts, which may contain personal or sensitive information in real-world deployments. 
Because RepeatMem materializes key-to-session associations and connects information distributed across multiple sessions, it may make sensitive information easier to identify or infer by linking otherwise fragmented memory contents. 
This increased accessibility could amplify privacy risks if the underlying memory is not properly protected. 
Therefore, RepeatMem should inherit the access-control, retention, and deletion policies of the host memory system. 
We checked the licenses of artifacts used in this work.
In particular, to ensure compliance with the licensing terms of the MemoryData framework, our released code specifies MemoryData as an external dependency to be installed separately.
Additionally, parts of the codebase were implemented with assistance from generative AI and checked by the authors.

\bibliography{custom}   

\newpage

\appendix

\section{Appendix}

\subsection{Fusion Algorithms}
\label{subsec:fusion-algs}

We test the robustness of our denoising method to the fusion choice by comparing the default RRF with representative alternatives, CombSUM~\cite{fox1994combination} and RBC~\cite{bailey2017retrieval}. 
Table~\ref{tab:fusion} shows that all three fusion methods consistently outperform native retrieval across all benchmarks, confirming that our gains do not depend on a specific fusion rule. 
We also observe that the best method varies by benchmark (e.g., RBC on BEAM); we use RRF as our default because it remains consistently competitive without requiring score calibration.

\begin{table}[htb!]
\centering
\small
\resizebox{\columnwidth}{!}
{
\begin{tabular}{lccc}
\toprule
\textbf{Fusion Algs.} & \textbf{LongMemEval} & \textbf{BEAM} & \textbf{MemBench} \\
\midrule
No fusion & 65.5 & 36.6 & 41.6 \\
\midrule
CombSUM & 80.6 & 43.1 & 53.4 \\
RBC     & 86.5 & \textbf{45.3} & \textbf{57.1} \\
RRF     & \textbf{86.6} & 44.6 & 55.2 \\
\bottomrule
\end{tabular}
}
\caption{Average nDCG@10 (\%) for different fusion algorithms. 
All fusion methods consistently outperform native retrieval across all three benchmarks.
\textit{No fusion} means the average of three native memory baselines.
}
\label{tab:fusion}
\end{table}




\subsection{Selection Expression Parsing}
\label{appendix:ast}

RepeatMem uses Python-like syntax only as a surface representation of the selection language.
The generated expression is never evaluated using Python \texttt{eval} or \texttt{exec}.
Instead, we first construct a Python AST and recursively interpret only a fixed set of permitted node patterns.
This yields a deterministic mapping from the generated expression $\hat{\pi}_q$ to the logical selection program $\pi_q$ defined in Equation~\ref{eq:grammar}.

\paragraph{Permitted AST Constructs}
The parser accepts a single expression and recursively validates each AST node.
Table~\ref{tab:python-grammar} summarizes the permitted surface syntax and its corresponding logical construct.

\begin{table}[t]
\centering
\resizebox{\columnwidth}{!}{
\begin{tabular}{lll}
\toprule
Surface syntax & AST construct & Selection program \\
\midrule
\texttt{key("e")} &
\texttt{Call(key, "e")} &
$\mathrm{key}(e)$ \\
\texttt{X and Y} &
\texttt{BoolOp(And, ...)} &
$\pi_X \wedge \pi_Y$ \\
\texttt{X or Y} &
\texttt{BoolOp(Or, ...)} &
$\pi_X \vee \pi_Y$ \\
\texttt{not X} &
\texttt{UnaryOp(Not, ...)} &
$\neg \pi_X$ \\
\texttt{none()} &
\texttt{Call(none)} &
$\emptyset$ \\
\bottomrule
\end{tabular}
}
\caption{Mapping from the Python-like surface syntax to the RepeatMem selection language.}
\label{tab:python-grammar}
\end{table}

A \texttt{key()} node must contain exactly one quoted string argument, and the resulting identifier must correspond to an existing key in $\mathcal{I}_t$.
The \texttt{none()} function accepts no arguments.
Boolean expressions admit only \texttt{and}, \texttt{or}, and unary \texttt{not}.
Function calls with other names, keyword arguments, unknown key identifiers, or any other AST node type are rejected.

\paragraph{Recursive Translation}
Let $T(n)$ denote the translation of an accepted AST node $n$ into the selection language.
The parser applies the following rules:
\begin{align*}
T(\texttt{key("e")}) &= \mathrm{key}(e), \\
T(\texttt{X and Y}) &= T(X) \wedge T(Y), \\
T(\texttt{X or Y}) &= T(X) \vee T(Y), \\
T(\texttt{not X}) &= \neg T(X), \\
T(\texttt{none()}) &= \emptyset
\end{align*}
For Boolean nodes with more than two operands, the same operator is applied recursively over all child expressions.
Because Python assigns precedence in the order \texttt{not}, \texttt{and}, and \texttt{or}, parentheses and operator precedence are resolved by the Python AST before this translation.

\paragraph{Validation and Safety}
Before interpretation, RepeatMem requires the model output to contain a single selection expression and bounds both its textual length and AST size.
After parsing, every node is checked against the whitelist above.
In particular, arbitrary attribute access, arithmetic expressions, comprehensions, imports, and arbitrary function calls have no corresponding parser rule and therefore cannot affect retrieval.
The parser also verifies every referenced key against the current index before accessing its posting list.
Consequently, the Python-like expression serves only as a convenient serialization of $\pi_q$, rather than executable Python code.

For robustness, the implementation additionally tolerates a single assignment of the form \texttt{docs = <expression>} and normalizes a small number of unambiguous formatting errors produced by the language model.
These normalization rules do not extend the selection language in Equation~\ref{eq:grammar}; after normalization, the resulting expression must still satisfy the same AST whitelist and key-validation rules.

\subsection{Robustness to Model Variations}
\label{appendix:model-variations}
To evaluate robustness across different models, we also report retrieval results using OpenAI's \texttt{gpt-6-luna} as the LLM and \texttt{text-embedding-3-small} as the embedding model. 
Table~\ref{tab:repeatmem_gpt6_luna} presents these results.
As discussed in Section~\ref{subsec:retrieval-results}, our method consistently demonstrates superior performance compared to the three state-of-the-art AMLs, indicating that our approach remains robust to variations in the underlying models.

\begin{table*}[t]
\centering
\resizebox{\textwidth}{!}
{
\begin{tabular}{l ccc ccc ccc}
\toprule
\multirow{2}{*}{\textbf{Method}} 
& \multicolumn{3}{c}{\textbf{LongMemEval}}
& \multicolumn{3}{c}{\textbf{BEAM}}
& \multicolumn{3}{c}{\textbf{MemBench}} \\
\cmidrule(lr){2-4}
\cmidrule(lr){5-7}
\cmidrule(lr){8-10}
& R@10 & nDCG@10 & FC@10
& R@10 & nDCG@10 & FC@10
& R@10 & nDCG@10 & FC@10 \\
\midrule
Mem0
& 98.5 & 97.0 & 96.6
& 9.2 & 8.8 & 3.4
& 25.3 & 23.8 & 0.2 \\
\quad + RepeatMem \textbf{(ours)}
& \textbf{99.5} & \textbf{97.3} & \textbf{98.8}
& \textbf{48.8} & \textbf{33.6} & \textbf{33.5}
& \textbf{46.3} & \textbf{51.7} & \textbf{4.7} \\
\hdashline
A-Mem
& 94.0 & 86.6 & 90.8
& 61.8 & 50.7 & 48.2
& {50.3} & {53.0} & {7.6} \\
\quad + RepeatMem \textbf{(ours)}
& \textbf{97.0} & \textbf{93.6} & \textbf{95.4}
& \textbf{64.9} & \textbf{54.7} & \textbf{51.3}
& {\textbf{60.1}} & {\textbf{64.0}} & {\textbf{16.6}} \\
\hdashline
LightMem
& 94.5 & 86.8 & 90.8
& 62.7 & 50.9 & 50.1
& 62.0 & 65.0 & 21.7 \\
\quad + RepeatMem \textbf{(ours)}
& \textbf{97.4} & \textbf{93.9} & \textbf{95.8}
& \textbf{66.4} & \textbf{55.2} & \textbf{53.0}
& \textbf{67.7} & \textbf{70.4} & \textbf{30.3} \\
\bottomrule
\end{tabular}
}
\vspace{-0.2cm}
\caption{Retrieval performance (\%) of RepeatMem and AMLs using \texttt{gpt-6-luna} across agent memory datasets.}
\vspace{-0.1cm}
\label{tab:repeatmem_gpt6_luna}
\end{table*}

\subsection{Where Does Scope-Aware Retrieval Help?}

We further analyze FC@10 improvements by question type.
On LongMemEval, A-Mem obtains its largest gains on multi-session
questions ($13.5$ points), preference questions ($13.3$), and
temporal questions ($10.5$).
Mem0 benefits strongly on user facts ($21.4$), preferences
($16.7$), and assistant facts ($16.1$).
Even LightMem, whose native retrieval is close to saturation,
improves by $5.3$ points on multi-session questions.

The pattern becomes clearer on BEAM.
A-Mem improves by $22.5$ points on temporal reasoning,
$20.0$ points on contradiction resolution, and $12.5$ points on
multi-session reasoning, while LightMem gains $10.0$ points on
temporal reasoning.
These categories commonly require evidence distributed across
multiple sessions or the reconciliation of sessions under an explicit
scope, matching the retrieval structure targeted by RepeatMem.

\subsection{Qualitative Analysis}
\label{subsec:qualitative-analysis}

We examine two BEAM cases that illustrate how RepeatMem improves scope-complete retrieval through complementary mechanisms.

\paragraph{Recovering Evidence Missing from Native Retrieval}
A summarization query asks how the user's interactions and work with Robert developed over time.
Answering the query requires five sessions spanning their initial meeting, writing decisions, feedback, and subsequent follow-up.
LightMem retrieves only three of these sessions within its top-10.
More importantly, one required session does not appear even within its top-30 results, showing that reranking the native candidates alone cannot recover the complete evidence set.

RepeatMem expands the candidate set through its key-to-session index.
For example, keys describing Robert's recommendation to strengthen the warrants for a gender-bias argument and his suggestion of journal submission retrieve two missing sessions.
After fusion, these sessions are ranked fourth and fifth, increasing Recall@10 from $3/5$ to $5/5$.
The resulting downstream answer is also preferred over the native answer by both evaluators.
This example demonstrates the primary role of RepeatMem: its query-dependent scope can expose relevant sessions that are absent from the native retriever's candidate set.

\paragraph{Combining Distributed Evidence Across Memories}
A temporal-reasoning query asks for the number of days between the planned completion of a cover-letter revision and a later Zoom meeting with a creative director.
The answer requires two dates stored in different sessions: April 5 and April 21.
LightMem ranks the former session second but the latter twelfth, yielding Recall@10 of only $1/2$.

RepeatMem compiles the query into an OR-based selection expression over multiple keys.
Among them, one key identifies the April 5 revision deadline and another identifies the Zoom meeting, with each posting list containing a different gold session.
Their union therefore exposes both pieces of evidence despite their being distributed across memories.
After fusion, the two sessions are ranked first and fifth, increasing Recall@10 from $1/2$ to $2/2$.
Correspondingly, the native downstream answer estimates an interval of 10--15 days, whereas the RepeatMem-augmented answer correctly derives 16 days from the retrieved dates.

This case illustrates why scope-complete retrieval should operate over a \emph{set} of memories rather than require a single memory to capture the full query scope.
A query may specify several relevant anchors whose evidence is distributed across different sessions; RepeatMem uses their composed postings to construct the retrieval scope collectively.

\paragraph{Fusion Non-Monotonicity}
The current denoising stage also does not guarantee monotonic preservation of native evidence. In one BEAM knowledge-update example, A-Mem retrieves both gold documents natively but retains only one after fixed-budget RRF fusion, whereas LightMem preserves both. Thus, fusion can occasionally displace already retrieved evidence when the output budget is fixed. This limitation is orthogonal to scope inference and motivates retrieval aggregation mechanisms that preserve high-confidence native evidence.

\subsection{Prompts for RepeatMem and Full-scan}
\label{appendix:prompts-repeatmem}

We use the following prompts for the key generation function $G(\cdot)$, the program generation LLM in $\mathrm{LLMCompile}(\cdot)$, and the full-scan method. 
Specifically, for key generation, the prompt is provided as the system message, and the raw context serves as the user input.

\begin{tcolorbox}[title=\textbf{Key generation prompt}, colback=gray!5, colframe=gray!50!black, sharp corners, breakable , fontupper=\small]
Extract concise retrieval key phrases from the user's memory passage.
Include named entities, projects, features, preferences, concerns, actions, dates, and
technical concepts that a later question may use to retrieve this passage. Treat requests
and questions as memories of what the user wanted, asked about, or was concerned about.
Every key must be a meaningful phrase copied verbatim from the supplied passage. Do not
invent, paraphrase, or copy phrases from instructions or examples.
Return only JSON: {"named\_entities":["exact phrase from passage"]}
\end{tcolorbox}

\begin{tcolorbox}[title=\textbf{Program generation prompt}, colback=gray!5, colframe=gray!50!black, sharp corners, breakable, fontupper=\small]
\textbf{[System]}\\
You compile a safe RepeatMem document-selection expression.
Map query concepts to supplied key row IDs and combine their document posting sets with
Python-like boolean operators. Use only the documented DSL and supplied row IDs. Never
repeat `docs =` inside an expression. Choose the smallest sufficient set of semantic
keys. Return valid JSON containing exactly one selection\_expression string.

\vspace{0.2cm}
\textbf{[User]}\\
Compile one RepeatMem selection expression for this query.\\
\\
DSL ({SELECTION\_LANGUAGE}):\\
- `key("R0001")`: documents posted under one supplied key row.\\
- `X and Y`: strict same-document intersection (only when one document must contain both).\\
- `X or Y`: document-set union.\\
- `not X`: complement relative to every document in this corpus.\\
- Parentheses control precedence; Python precedence (`not`, `and`, `or`) also applies.\\
- `none()` selects no documents.\\
- Use `not` for an actual exclusion constraint, normally together with a positive key.\\
- Use `or` when a question needs multiple facts, events, people, projects,
  sessions, dates, comparisons, temporal ordering, summaries, or aggregation.
  Relevant evidence can live in different documents, so do not intersect those keys.\\
- Use `and` only when the query explicitly requires every selected concept.
  Evidence may be distributed: retrieval keeps each required key's postings and ranks
  documents by distance to the program's satisfying assignments.\\
- Choose the smallest sufficient set of directly relevant keys; do not enumerate every
  vaguely related row.\\
- Never invent row IDs, functions, attributes, comparisons, or other Python syntax.
- Return a bare expression. Do not include `docs =` anywhere.\\
\\
To express "project A but not project B" after mapping concepts to rows:
`key("<A\_ROW\_ID>") and not key("<B\_ROW\_ID>")`\\
\\
RepeatMem key rows:\\
\{json.dumps(compact, ensure\_ascii=False)\}\\
\\
Query:\\
\{query\}\\
\\
Return valid JSON only. This is a syntax example using supplied IDs; select keys according to the query rather than copying the example:\\
{example\_response}\\
\end{tcolorbox}

\begin{tcolorbox}[title=\textbf{Full-scan retrieval prompt}, colback=gray!5, colframe=gray!50!black, sharp corners, breakable, fontupper=\small]
\textbf{[System]}\\
You are a high-recall memory retrieval judge. Examine the one memory session supplied by the user against the question. Score how useful this session is for answering the question, including multi-hop evidence and date constraints. Do not assume other sessions exist. Return JSON only: \{"relevance\_score": 0$|$1$|$2$|$3$|$4, "is\_relevant": true$|$false, "rationale": "brief evidence-based reason"\}. Score 4 for direct answer evidence, 3 for strong necessary supporting evidence, 2 for plausibly useful evidence, 1 for weak topical overlap, and 0 for no useful evidence.

\vspace{0.2cm}
\textbf{[User]}\\
Question date (use as the current/reference date): \{question\_date\}\\
Use this date when interpreting relative dates and times.\\
\\
Question: \{question\}\\
Memory session to examine:\\
Session \{session\_id\} (\{session\_date\})\\
\{Role\}: \{message\}\\
\{Role\}: \{message\}\\
\dots
\end{tcolorbox}

\subsection{Prompts for Evaluations}
\label{appendix:prompts-eval}

For generation and LLM-as-a-judge evaluation, respectively, we use the following prompts. 
Specifically, for answer generation, the prompt is provided as the system message, and the query serves as the user input.

\begin{tcolorbox}[title=\textbf{Answer generation prompt}, colback=gray!5, colframe=gray!50!black, sharp corners, breakable, fontupper=\small]
You are a highly precise analytical assistant. Answer the question strictly based ONLY on the provided Context below.

\textbf{Strict Guidelines:}
\begin{enumerate}
    \item \textbf{Maximum Precision:} Be concise. Do not add conversational filler, polite phrases, or unnecessary explanations.
    \item \textbf{Keyword Preservation:} You MUST include specific keywords, proper nouns, numbers, and technical terms EXACTLY as they appear in the Context. Do not paraphrase key entities.
    \item \textbf{No External Knowledge:} Do not use any knowledge outside the provided Context.
    \item \textbf{Mandatory Citation:} You MUST cite the title of the source content used for the answer. Append the citation in the format [Title] immediately after the relevant information.
\end{enumerate}
\end{tcolorbox}

\begin{tcolorbox}[title=\textbf{LLM-as-a-Judge prompt}, colback=gray!5, colframe=gray!50!black, sharp corners, breakable, fontupper=\small]
\textbf{[System]} \\
You are an expert evaluator. Compare two answers to the same question using only the supplied reference answer. Do not use external knowledge. Judge factual correctness before style. An answer that contradicts or invents facts beyond the reference must not win.

\vspace{0.2cm}
\textbf{[User]} \\
\textbf{--- Goal ---} \\
Evaluate Answer 1 and Answer 2 for the question below. The reference answer is the only factual authority.

\textbf{--- Criteria ---}
\begin{itemize}
    \item \textbf{Comprehensiveness:} correct coverage of the aspects required by the question and reference.
    \item \textbf{Diversity:} coverage of distinct relevant facts or perspectives from the reference, without redundancy or unsupported additions.
    \item \textbf{Empowerment:} whether the answer gives the reader a correct, usable basis for an informed judgment.
\end{itemize}

For each criterion and Overall Winner, select exactly "Answer 1", "Answer 2". Explain briefly and identify material factual errors or omissions.

\vspace{0.15cm}
\noindent
Question: \\
\{question\}

\vspace{0.15cm}
\noindent
Reference answer: \\
\{reference\}

\vspace{0.15cm}
\noindent
Answer 1: \\
\{answer\_1\}

\vspace{0.15cm}
\noindent
Answer 2: \\
\{answer\_2\}

\vspace{0.2cm}
Evaluate both answers. Output your evaluation in the following \textbf{JSON format}:\\
{\ttfamily
\{ \\
\hspace*{0.5cm} "Comprehensiveness": \{ "Winner": "[Answer 1 or Answer 2]", "Explanation": "..." \}, \\
\hspace*{0.5cm} "Diversity": \{ "Winner": "[Answer 1 or Answer 2]", "Explanation": "..." \}, \\
\hspace*{0.5cm} "Empowerment": \{ "Winner": "[Answer 1 or Answer 2]", "Explanation": "..." \}, \\
\hspace*{0.5cm} "Overall Winner": \{ "Winner": "[Answer 1 or Answer 2]", "Explanation": "..." \} \\
\}
}
\end{tcolorbox}

\end{document}